\documentclass[letterpaper,twocolumn,10pt]{article}
\usepackage{usenix-2020-09}

\usepackage{amsmath}
\usepackage{graphicx}
\usepackage{booktabs}
\usepackage{array}
\usepackage{subcaption}
\usepackage{algorithm}
\usepackage{algpseudocode}
\usepackage{xcolor}
\usepackage{url}

\graphicspath{{figures/}}

\makeatletter
\renewcommand\paragraph{\@startsection{paragraph}{4}{\z@}%
  {1.8ex \@plus .4ex \@minus .2ex}%
  {-1em}%
  {\normalfont\normalsize\bfseries}}
\makeatother

\newif\ifsubmission
\submissionfalse

\date{}
\title{DIC: Decoupling GPU-Initiated Communication\\
       from RNIC Control Interfaces}

\newcommand{\dicname}[2]{\mbox{#1\textsuperscript{#2}}}
\newcommand{\dicorg}[2]{\mbox{\textsuperscript{#1}#2}}
\newcommand{\dicmail}[2]{\mbox{\{#1\}@#2}}
\author{%
\parbox{\dimexpr\textwidth-2\tabcolsep\relax}{\centering\normalfont\normalsize
\dicname{Yi Liu}{1,2}, \dicname{Shukun Li}{1},
\dicname{Zhongliang Zhou}{1}, \dicname{Tian Pan}{2,*},
\dicname{Lin Li}{3}, \dicname{Zefeng Wang}{1}, \dicname{Yitao Tan}{1,\textdagger},
\dicname{Shengbing Yang}{1}\\
\dicname{Yanjie Lei}{1}, \dicname{Anran Zhai}{1}, \dicname{Pinquan He}{1},
\dicname{Yunlong Jia}{1}, \dicname{Zhengli Kang}{1}, \dicname{Yihua Meng}{1},
\dicname{Hao Wang}{2,1}, \dicname{Ziyang Yang}{2,1}\\
\dicname{Xi Sheng}{4}, \dicname{Lixin Niu}{1}, \dicname{Mao Miao}{1,*},
\dicname{Yongzhan He}{1}, \dicname{Hai Du}{1}, \dicname{Peilong Wang}{1},
\dicname{Zhenyu Hou}{1}, \dicname{Dou Shen}{1,*}\\[3pt]
\small
\dicorg{1}{Baidu (China) Co., Ltd.}\qquad
\dicorg{2}{Beijing University of Posts and Telecommunications}\\[1pt]
\dicorg{3}{Beijing Yoroo Tech Co., Ltd.}\qquad
\dicorg{4}{Zhuhai Xingyun Zhilian Technology Co., Ltd.}\\[3pt]
\footnotesize
\dicmail{lishukun01, zhouzhongliang, wangzefeng01, tanyitao, yangshengbing, leiyanjie}{baidu.com}\\
\dicmail{zhaianran, hepinquan, jiayunlong, kangzhengli, mengyihua, miaomao01}{baidu.com}\\
\dicmail{niulixin, heyongzhan, duhai02, wangpeilong01, houzhenyu, shendou}{baidu.com}\\
\dicmail{liu\_yi, pan, h.wang, yziyang}{bupt.edu.cn}\qquad
\mbox{lilin@yoroo-tech.com}\qquad\mbox{steven.sheng@nebula-matrix.com}\\[2pt]
\textsuperscript{*}Corresponding authors.\qquad
\textsuperscript{\textdagger}Yitao Tan contributed to this work while at Baidu.}}

\begin{document}

\maketitle

\begin{abstract}
In Mixture-of-Experts (MoE) inference, GPU kernels determine the destination
and size of each transfer at run time.  Two common software paths use host
proxy threads or GPU threads to build work-queue entries (WQEs) for a remote
direct memory access (RDMA) network interface card (RNIC).  The former relies
on host proxy threads; the latter brings RNIC-specific memory registration keys,
queue state, and WQE formats into GPU code.

We present DIC, which decouples GPU-initiated communication from the RNIC's
control interface.  The initiator publishes a 64-byte Communication Offloading
Request Descriptor (CORD) in its own memory, specifying memory handles,
offsets, a length, and an optional synchronization action.  A NIC-local
executor translates each CORD into one or two WQEs and submits them to the
existing RDMA engine.  It uses the host send queue as backing storage for
the WQE cache and tracks request completion with compact metadata.

We implement DIC on a 400\,Gb/s FPGA RNIC and evaluate it on up to 16 H20 GPUs.
With two GPUs on the same node, each using its own RNIC, mean round-trip
latency for a 4-byte \texttt{put+signal} is 20.3\,$\mu$s with DIC versus
26.4\,$\mu$s with the RNIC vendor's port of IBGDA.  With NVLink disabled, DIC's
combine latency is close to IBGDA's in DeepEP's low-latency mode at EP8 and
EP16.  At 8--32 tokens per rank, DIC's dispatch latency is about 5--10\% lower
than IBGDA's. At 128 tokens per rank, it is 12.7\% higher at EP8 and 6.7\%
higher at EP16. On the normal path, DIC requires no
host proxy thread to handle submission or completion for each request.
\end{abstract}

\section{Introduction}
\label{sec:introduction}

Large language models increasingly use expert sparsity to keep a large model
capacity while lowering the computation per token.  A Mixture-of-Experts (MoE)
model activates only some of its experts.  The destination nodes and the data
volume of expert-parallel communication are decided by a GPU kernel from the
routing result at run time, so one exchange usually consists of many
fine-grained cross-node transfers~\cite{deepep}.  For every request the system
must build a work-queue entry (WQE) that the remote direct memory access (RDMA)
network interface card (RNIC) can execute, submit it, and notify the initiator
when the transfer completes.  When each transfer carries little data, the fixed
cost of WQE construction, submission, and completion handling takes a large
share of the time.  This paper studies who should do the work of building these
WQEs.

A CPU proxy lets the GPU write a device-independent descriptor; a host thread
parses the request and submits it through the RNIC interface.  This path keeps
the initiator isolated from the specific RNIC.  Prior work shows that a tuned
CPU proxy can approach the latency of direct GPU
submission~\cite{hamidouche2026gin,mao2026ucclep,oh2026perseus,baydamirli2026dissecting}.
Its fast path uses busy-polling host threads, so the number of host cores,
thread pinning, NUMA placement, core sharing, and CPU quotas affect
communication latency, especially in the tail.  Proxy threads also share host
cores with other inference-serving components such as tokenization and
scheduling~\cite{chung2026cpuslowdown}.

Direct GPU submission lets GPU threads fill in WQEs and write the RNIC doorbell
themselves, which removes host threads from the run-time path.  To submit, the
GPU code needs the memory-registration keys, the queue-pair (QP) state, the send
queue position, the WQE layout, the doorbell format, and the completion format.
These are defined by the RNIC implementation, so moving to another RNIC or
another accelerator (we write xPU for any accelerator) means adapting the
device-side submission path again.  Accelerators are diversifying: beyond NVIDIA
and AMD GPUs~\cite{smith2024mi300}, specialized accelerators such as
TPUs~\cite{jouppi2017tpu,jouppi2023tpuv4,jouppi2026ironwood},
Trainium~\cite{fu2024trainium}, MTIA~\cite{firoozshahian2023mtia},
Ascend~\cite{liao2021ascend}, Gaudi~\cite{kaplan2024gaudi3},
Groq~\cite{abts2020tsp}, and SambaNova~\cite{prabhakar2024sn40l} are entering
datacenters~\cite{hennessy2019golden,dally2020dsa,reuther2022accelerators,silvano2025survey},
and training and inference systems that mix accelerators or NICs from several
vendors in one cluster have
appeared~\cite{mei2025helix,guo2025cephalo,kim2026hetccl,yang2024holmes}.  Each
xPU has its own programming model and device-side communication library, so the
adaptation cost of direct GPU submission grows with the number of xPU types.

Some systems already move communication control to the NIC.
OpenRDMA~\cite{ji2026openrdma} reconstructs WQEs from doorbell tokens submitted
by the GPU, while NCCL GPI~\cite{nccl-gpi-docs,nccl-issue-2226} delegates
communication control to a NIC engine.  Implementing such an interface on an
existing RNIC raises two questions.  Where can the engine retrieve a
NIC-generated WQE after cache eviction?  When a request expands into multiple
WQEs, how does the NIC report request completion progress to the GPU?

We observe that most of the state needed to build a WQE already resides in the
RNIC and stays fixed once connections are established.  What changes per
transfer is the memory handle, the offset, the length, and the synchronization
action.  Given these run-time parameters from the initiator, the RNIC can fill
in addresses, keys, QPs, and WQE fields from pre-installed context.
Communication intent and RNIC execution state can thus be expressed separately.

\begin{figure}[t]
  \centering
  \includegraphics[width=\columnwidth]{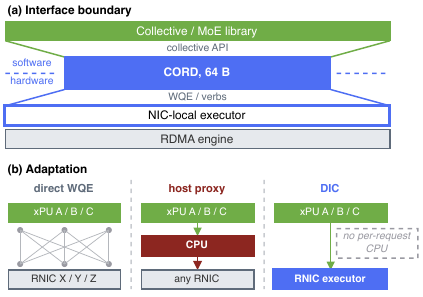}
  \caption{Adaptation scope of each submission path, and DIC's interface
  boundary.}
  \label{fig:teaser}
\end{figure}

Based on this observation we present DIC (Figure~\ref{fig:teaser}).  An xPU
writes each communication request into a Communication Offloading Request
Descriptor (CORD); a NIC-local executor parses the CORD, builds WQEs, and hands
them to the existing RDMA engine.  The CPU registers memory, establishes
connections, and installs context, while run-time requests are handled in the
RNIC datapath.  The executor stores a recovery copy of each generated WQE in
the host send queue and uses WQE completion notifications to advance a
consumer index (CI) in request order (\S\ref{sec:executor}).

We implement DIC on a commercial programmable FPGA RNIC, reuse its RDMA engine,
transport queues, and host DMA path, and integrate the executor with a driver
and the NVIDIA Collective Communications Library (NCCL).  With two H20 GPUs
on the same node, each using its own RNIC, a 4-byte \texttt{put+signal} round
trip takes 20.3\,$\mu$s with DIC and 26.4\,$\mu$s with the RNIC vendor's IBGDA
port.  One or two threads per DIC rank sustain CPU utilization above 50\%,
compared with 16 or 17 for the GIN proxy.  The executor occupies 2.0\% of the
device's block RAM.

This paper makes the following contributions:

\begin{itemize}
\item \textbf{An intent-level interface.}  CORD separates the memory handle,
  offset, length, and synchronization action that change at run time on the xPU
  from the RNIC's private execution state.
\item \textbf{NIC-local execution.}  A NIC-local executor parses CORDs, builds
  WQEs, and confirms completion in the datapath; the host performs only
  initialization and control operations.
\item \textbf{Integration with an existing engine and prototype evaluation.}
  Recovery copies in the host send queue and in-order completion reporting
  let the executor reuse the existing RDMA engine and track in-flight requests
  with compact metadata.  We evaluate performance, host
  resource use, hardware cost, and adaptation cost on a two-node, 16-GPU
  testbed.
\end{itemize}

\section{Background and Motivation}
\label{sec:background}

This section first describes how an RDMA request executes and what MoE
communication looks like, then analyzes the costs of two common software paths,
CPU proxies and direct GPU submission, and finally derives DIC's design principles
from where the RNIC state lives.

\subsection{RDMA Execution Model}
\label{sec:rdma-basics}

Host software registers a memory region (MR) and receives an \texttt{lkey} for
local access and an \texttt{rkey} that a peer must present for remote access.  A
queue pair (QP) holds the transport state for communicating with one peer.  A
sender writes a work-queue entry (WQE) into the QP's send queue (SQ) and then
writes the doorbell to notify the RNIC.  A WQE is a device-specific descriptor
that carries the opcode, addresses, keys, and control fields.  After the peer
acknowledges the transfer, the RNIC writes a completion-queue entry (CQE), and
the initiator then reclaims the WQE and the data buffer.

We refer to MRs and keys, QP state, the SQ organization, the WQE layout, the
doorbell format, and the CQE format as \emph{RNIC execution state}.  This state
differs across vendors.  A communication request itself only needs to state the
memory range to move, the peer, and the synchronization action.  Who builds the
WQE determines which RNIC execution state the initiator must understand and
which resources the run-time path consumes.

\subsection{MoE Communication}
\label{sec:moe}

\begin{figure}[t]
  \centering
  \includegraphics[width=\columnwidth]{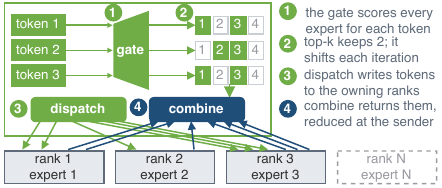}
  \caption{One MoE layer: dispatch and combine.}
  \label{fig:moe}
\end{figure}

An MoE layer replaces a transformer's feed-forward sublayer with a set of
experts.  The router selects $k$ experts for each token, and the selected
experts sit on different nodes.  Each layer first sends token representations to
those nodes (dispatch) and then retrieves the expert outputs (combine), forming
the all-to-all exchange of expert parallelism (Figure~\ref{fig:moe}).  The
routing result depends on the input, so the nodes an iteration reaches and the
bytes each node receives change from iteration to iteration, and one iteration
contains many transfers with small payloads.

\begin{figure*}[t]
  \centering
  \includegraphics[width=0.98\textwidth]{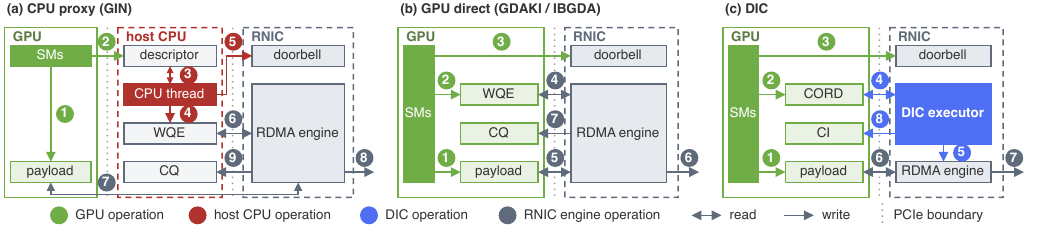}
  \caption{One request under three placements: (a) a host thread builds the WQE,
  (b) the initiator builds it, (c) DIC: the initiator only describes the
  transfer and a NIC-local executor builds the WQE (\S\ref{sec:architecture}).}
  \label{fig:placement}
\end{figure*}

Routing and request generation both happen inside the GPU kernel.  The kernel
produces communication requests, whereas the RNIC needs keys, QP state, and
WQEs in its own format.  Every transfer therefore requires a WQE built from that
state and a notification to the kernel that the buffer may be reused.  Two
common software paths build the WQE on a host proxy thread or on the GPU
(Figure~\ref{fig:placement}(a,b)); \S\ref{sec:cpu-proxy} and
\S\ref{sec:gpu-direct} analyze the two.

\subsection{The CPU Proxy and Its Host-Core Use}
\label{sec:cpu-proxy}

\paragraph{A CPU proxy builds WQEs on host threads.}
The GPU writes a device-independent descriptor; a host proxy thread converts it
into a WQE, submits it, and polls for completion.  GPU code never touches RNIC
execution state, so one initiator implementation runs on different RNICs.
NVSHMEM's IBRC transport, the proxy backend of NCCL
GIN~\cite{hamidouche2026gin}, UCCL-EP (UEP)~\cite{mao2026ucclep}, and
MSCCL++~\cite{hwang2026mscclpp} all use this structure.

\begin{figure}[t]
  \centering
  \includegraphics[width=\columnwidth]{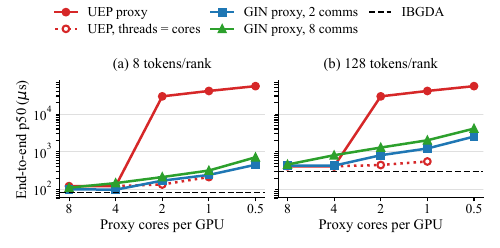}
  \caption{DeepEP EP16 end-to-end p50 against the number of proxy cores per
  GPU, log scale.  Hollow markers are UEP configurations with as many threads as
  cores.}
  \label{fig:proxy-cores}
\end{figure}

\paragraph{A tuned proxy can approach direct GPU
submission when enough CPU cores are dedicated
to it~\cite{oh2026perseus,baydamirli2026dissecting,yan2026kiwi}.}
On our testbed (\S\ref{sec:eval-setup}), with 4--8 proxy cores per GPU the GIN
proxy with 2 comms takes 99--102\,$\mu$s at 8 tokens per rank, against
83\,$\mu$s for IBGDA.  With fewer cores, the GIN proxy's p50 grows 1.4--2.2
times per halving. With threads matched to cores, the UEP proxy takes 136 and
214\,$\mu$s at two and one cores per GPU. When its four default threads are
given fewer than four cores per GPU, the UEP proxy's p50 reaches
29.5--55\,ms (Figure~\ref{fig:proxy-cores}).  Sharing proxy cores with the
main thread increases latency variability: with four proxy cores per GPU,
sharing cores with the main thread raises the UEP proxy's p50 to 23.5\,ms, and a
CPU quota raises both proxies' p99.9 to about 25\,ms (Table~\ref{tab:host}).

\paragraph{Busy polling keeps cores occupied when idle.}
Proxy threads busy-poll: on an 8-GPU node with 208 logical CPUs, the GIN proxy
with 8 comms occupies about 108 of them without traffic (Table~\ref{tab:host}).
Cores used for busy polling cannot go to other
tasks~\cite{ousterhout2019shenango,fried2024junction}, and some cloud
configurations provide as few as 3--6 vCPUs per GPU; LLM inference slows down
noticeably below 4--8 cores per GPU~\cite{chung2026cpuslowdown}.

\begin{table*}[t]
\begin{minipage}[b]{0.595\textwidth}
\captionsetup{justification=raggedright}
\caption{DeepEP EP16: CPU use (logical CPUs/node) and p50\,/\,p99.9 latency
($\mu$s) at 32 tokens/rank. Proxy baselines use four proxy cores/GPU.}
\label{tab:host}
\end{minipage}\hfill
\begin{minipage}[b]{0.375\textwidth}
\captionsetup{justification=raggedright}
\caption{NIC-dependent device-side lines of code.}
\label{tab:loc}
\end{minipage}\par\vspace{-9.5pt}
\footnotesize
\setlength{\tabcolsep}{3pt}
\begin{minipage}[t]{0.595\textwidth}
\centering
\sbox{0}{\begin{tabular*}{\linewidth}[t]{@{\extracolsep{\fill}}lrrrrr@{}}
\toprule
 & & & & \multicolumn{2}{c@{}}{GIN proxy} \\
\cmidrule(l){5-6}
 & IBGDA & DIC & UEP proxy & 2 comms & 8 comms \\
\midrule
Idle CPU use            & 7.2$^{*}$ & 8.0 & 30.9 & 28.4 & 107.5 \\
Ideal pinning           & 123\,/\,154 & 129\,/\,156 & 153\,/\,323 & 173\,/\,2{,}300 & --- \\
Cross-NUMA              & 124\,/\,156 & 129\,/\,156 & 157\,/\,274 & 311\,/\,4{,}102 & --- \\
Shared with main thread & 123\,/\,146 & 130\,/\,156 & 23{,}500\,/\,47{,}900 & 267\,/\,17{,}400 & --- \\
CPU quota               & 124\,/\,167 & 130\,/\,157 & 152\,/\,25{,}500 & 173\,/\,25{,}100 & --- \\
\bottomrule
\end{tabular*}}%
\usebox{0}\par\vspace{3pt}
\parbox{\wd0}{\scriptsize\raggedright
$^{*}$\,NVSHMEM's host proxy is outside IBGDA's submission path.}
\end{minipage}\hfill
\begin{minipage}[t]{0.375\textwidth}
\centering
\begin{tabular*}{\linewidth}[t]{@{\extracolsep{\fill}}lrrr@{}}
\toprule
 & NCCL & rocSHMEM & ROCm \\
\cmidrule[0pt](l){2-4}
NIC & GIN & GDA & XIO \\
\midrule
mlx5 (ConnectX)      & 3{,}999 & 1{,}290 & 557\vphantom{$^{*}$} \\
bnxt (Broadcom)      & ---     & 942     & 900\vphantom{$^{\dagger}$} \\
ionic (AMD Pollara)  & ---     & 892     & 925\vphantom{$^{\dagger}$} \\
EFA                  & 1{,}397 & ---     & ---\vphantom{$^{\dagger}$} \\
GPI (Spectrum-X)     & 924     & ---     & ---\vphantom{$^{\dagger}$} \\
\bottomrule
\end{tabular*}
\end{minipage}
\end{table*}
\subsection{Direct GPU Submission and Its Adaptation Cost}
\label{sec:gpu-direct}

\paragraph{Direct GPU submission builds WQEs on GPU threads.}
After the host establishes connections, it hands device code the send-queue
base, the doorbell address, and the memory keys.  GPU threads then build WQEs,
write the doorbell, and read CQEs themselves, and no proxy core is needed at run
time.  NVSHMEM's IBGDA~\cite{ibgda-blog} and the GDAKI backend of NCCL
GIN~\cite{hamidouche2026gin} take this approach, and DeepEP relies on them for
low latency~\cite{deepep}. Across the host conditions in Table~\ref{tab:host},
IBGDA's p50 stays between 123 and 124\,$\mu$s.

\paragraph{The cost is one device-side implementation per RNIC.}
The peer, offset, and length of an MoE transfer are known only inside the
kernel, so the GPU must build the WQE on the spot in the target RNIC's private
format, and keys, QP state, WQE layout, doorbell format, and CQE format all
enter GPU code.  Interfaces that only let the GPU trigger work pre-staged by the
host, such as HPE Slingshot CXI, cannot serve this workload~\cite{shan2026gicc}.
Table~\ref{tab:loc} counts the NIC-dependent device-side code in NCCL GIN,
rocSHMEM GDA~\cite{rocshmem-docs}, and ROCm XIO~\cite{rocm-xio}, whose RDMA
endpoint is derived from rocSHMEM GDA. The listed
implementations span 557--3{,}999 lines. For example, mlx5 is implemented once for NVIDIA GPUs and
again for AMD GPUs, and bnxt and ionic are implemented once more in each of the
two AMD libraries.  MORI implements mlx5, bnxt, and ionic separately as
well~\cite{mori}. Intel SHMEM supports GPU-initiated operations on Intel GPUs
but hands inter-node transfers to a host proxy~\cite{brooks2024ishmem}. EFA
first had only NCCL GIN's proxy backend and
later gained a
separate EFA-GDA backend~\cite{aws-gin,nccl-2312-notes}; the vendor of our FPGA
RNIC also ported IBGDA separately.

A platform without a matching implementation can fall back to the CPU
proxy.  With $n$ kinds of xPU and $m$ kinds of RNIC, up to $n\times m$
device-side implementations are needed.  Each path thus has a cost: the CPU
proxy uses host cores, and direct submission binds the RNIC format into the
initiator.

\subsection{Design Principles and Opportunity}
\label{sec:principles}
\label{sec:opportunity}

The two paths analyzed in \S\ref{sec:cpu-proxy} and \S\ref{sec:gpu-direct} lead
to two principles.

\paragraph{P1: the initiator expresses only what to transfer.}
The interface must let a GPU or another xPU describe a data transfer, learn of
its completion, and receive backpressure without knowing the NIC model, keys,
queue state, or WQE format.  The normal path must not require a host thread
to process each request.

\paragraph{P2: the executor reuses the existing RDMA engine.}
The executor should reuse the RNIC's existing transport, retransmission, and
completion mechanisms.  The peer RNIC need not be aware of the new submission
interface.

We also observe that existing communication patterns and NIC capabilities make
such a design feasible.  Although MoE communication is dynamic, the QPs, MRs,
and keys of each peer stay valid for the lifetime of the communication group,
and only the memory handle, offset, length, and synchronization action change
per transfer.  Meanwhile, programmable RNICs have become far more capable and
can add a stage in front of the existing RDMA engine that implements such an
interface.  The initiator then supplies only the fields that change per transfer
(P1), and the executor translates those fields into requests the existing RDMA
engine can process (P2; see \S\ref{sec:executor} and \S\ref{sec:implementation}).

\section{DIC Architecture}
\label{sec:architecture}

DIC splits one communication into three steps: the initiator publishes a CORD,
the NIC executor builds and submits WQEs, and the executor reports completion.
\S\ref{sec:cord-interface} describes the interface the initiator sees, CORD
publication through the PI and completion through the CI, and
\S\ref{sec:nic-executor} describes how the executor handles a CORD and which
host-installed tables it consults.

\subsection{The CORD Interface: Publication and Completion}
\label{sec:cord-interface}
\label{sec:submission}

\paragraph{A CORD describes one one-sided transfer.}
A CORD carries only what changes per transfer: memory handles, offsets, a
length, and an optional synchronization action.  The peer is determined by the
ring that holds the CORD; the CORD contains no address, key, QP number, WQE
layout, or doorbell format.  In the dispatch example, the CORD gives the window
handle, the offset and length of the tokens, and the identifier and increment of
the expert's arrival counter.

\paragraph{One CORD can describe both a transfer and a signal.}
The collective library handles topology selection, chunking, and scheduling.
For a transfer with a signal, the executor submits an RDMA write followed by
a fetch-and-add (FAA) on the same QP, which guarantees execution in that order.

\paragraph{The PI publishes CORDs and the CI returns slots.}
The initiator writes the CORD into the ring, then writes the new producer
index (PI) to the doorbell.  The publication protocol requires the entire CORD
to be visible to the executor before it parses the CORD and the source data
to be visible to the RNIC before it reads them.

The executor writes the consumer index (CI) back to initiator memory to mark
the contiguous prefix of completed requests.  The initiator may reuse a slot
and its source buffer only after the CI passes that slot.  Reclaiming slots
based on the fetch position alone could overwrite data still in flight.
The initiator publishes a new request only if PI minus CI is less than the
ring depth. Each producer reserves a slot atomically before writing the CORD
and advances the PI in reservation order, so a later slot is not published
before an earlier producer has written its CORD.

\paragraph{The initiator needs three capabilities.}
It writes memory that the RNIC can read by DMA, issues one MMIO write for the
doorbell, and polls a block of memory for the CI.  The direct path, by contrast,
lets the GPU read CQEs, so its completion side also depends on the RNIC's
format.  An xPU other than a GPU can publish CORDs and consume the CI the same
way.

\subsection{Responsibilities of the NIC-Local Executor}
\label{sec:nic-executor}

\paragraph{The host installs fixed-size tables at initialization.}
If every request looked up its context in host memory, cross-device accesses
would return to the critical path, and allocating context dynamically is hard to
realize in a fixed hardware pipeline.  The host therefore installs context into
tables of fixed dimensions when connections are set up.  The per-ring context
holds the CORD ring's base and depth, the QP, the send-queue base, and the CI
address in initiator memory.  The local-key table is indexed by memory handle,
and the remote-key table by the pair of memory handle and ring, because each
peer registers its own copy of a symmetric window.  The table dimensions are
fixed at synthesis (\S\ref{sec:dimensions}).

\begin{figure}[t]
  \centering
  \includegraphics[width=\columnwidth]{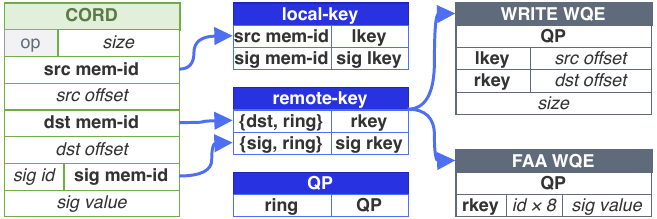}
  \caption{CORD-to-WQE translation. Bold fields index host-installed tables and
  are replaced; italic fields copy through.}
  \label{fig:cord-map}
\end{figure}

\paragraph{Translation from CORD to WQE.}
Figure~\ref{fig:cord-map} shows how the fields of one CORD become WQE fields.
Bold fields index the tables: the source handle selects the \texttt{lkey}, the
destination handle together with the ring selects the \texttt{rkey}, the signal
handle with the ring selects the signal \texttt{rkey}, and the ring selects the
QP.  Italic fields copy through: the offsets and size go into the RDMA write.  In
the dispatch example, the window handle yields the keys of the peer's copy of the
receive buffer, and the token offset and length are copied into the write.  When
the CORD carries a synchronization action, the executor also builds an FAA WQE
whose add value is the signal value, and the destination NIC applies the RDMA
FAA to the specified memory of the peer xPU.

\section{Queue-less Integration with the Existing RDMA Engine}
\label{sec:executor}

\emph{Queue-less} means that the executor of \S\ref{sec:nic-executor} adds no
separate queue to hold all in-flight WQEs.  Following P2, it reuses the RDMA
engine's caching, transport, and completion mechanisms.  It must provide
backing copies for evicted WQEs (\S\ref{sec:wqe-custody}) and translate WQE
completions into request-level progress that the initiator can use to reclaim
resources (\S\ref{sec:completion}).

\subsection{WQE Delivery and Cache Aging}
\label{sec:wqe-custody}
\label{sec:queue-less}

\paragraph{Difficulty \#1: a generated WQE has no backing copy.}
The executor writes WQEs into the RNIC's existing WQE cache.  The vendor sets
the cache's eviction rule, and entries age out over time.  A host-submitted WQE
is first written into the host send queue, and after its cache entry ages out
the engine fetches it again from there.  If a WQE generated by the executor
existed only in the cache, there would be nothing to fetch once it aged out.

\paragraph{The limits of an on-chip copy queue.}
Keeping all in-flight WQEs on chip requires a separate cache refill path and
enough space for the worst case.  With 512 rings of depth 256 and up to two
64-byte WQEs per CORD, the copies alone require 16\,MiB.  Limiting the number
of in-flight requests cannot prevent time-based aging.  Writing only to the
host send queue forces the engine to fetch every WQE (\S\ref{sec:eval-ablation}).

\begin{figure}[t]
  \centering
  \includegraphics[width=\columnwidth]{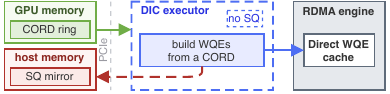}
  \caption{Solid edges are the normal path; the dashed edge is the copy written
  back to the host send queue, which the engine reads after the cache entry
  ages out.}
  \label{fig:wqe-mirror}
\end{figure}

\paragraph{Mechanism \#1: host backing and direct cache delivery.}
The executor first issues a write to the corresponding entry in the host send
queue (SQ).  Without waiting for the write to complete, it delivers the same
WQE directly to the engine's cache (Figure~\ref{fig:wqe-mirror}).  A cache hit
requires no host memory read.  If the entry ages out, the engine fetches the
copy from the host SQ via its existing refill path.

Two conditions must hold for the copy to be valid.  First, the refill read
must see the write to the host SQ for that WQE. The mirror write does not
use relaxed ordering and is issued before the WQE enters the cache; PCIe
ordering then prevents the refill read from passing the earlier posted write
from the same requester.  Second, the executor must not overwrite the copy
while the WQE is in flight.  Each CORD generates at most
two WQEs, so reserving two host SQ entries per CORD slot satisfies the second
condition with in-order reclamation.

\paragraph{Cost.}
Each WQE adds one asynchronous DMA write to host memory, which consumes PCIe
bandwidth but stays off the request's critical path.  An aged entry adds one
fetch: when only the host send queue is written and the engine fetches every
WQE, the round trip of a 4-byte put\,+\,signal grows by 2.7\,$\mu$s
(\S\ref{sec:eval-ablation}).

\subsection{Completion and Resource Reclamation}
\label{sec:completion}

\paragraph{Difficulty \#2: confirming completion and reclaiming resources.}
The initiator uses the CI to reclaim ring slots and source buffers.  A plain
transfer generates one WQE and a transfer with a signal generates two, so a
WQE's SQ position does not directly identify its CORD slot.  If the CI passes
an unfinished slot, the initiator may overwrite data still in flight.  If the
CI advances too slowly, the initiator may run out of slots and stall.

\begin{figure}[t]
  \centering
  \includegraphics[width=\columnwidth]{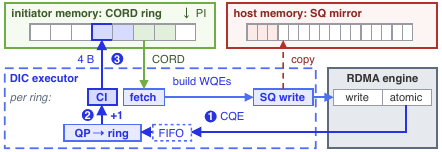}
  \caption{The completion path.  On the ring, blue slots are in-flight CORDs,
  green slots are published but not yet fetched, and the outlined slot is the
  CORD that this CQE completes.}
  \label{fig:roundtrip}
\end{figure}

\paragraph{Mechanism \#2: one completion request and in-order CI advancement.}
The executor requests a success CQE only for the last WQE of each CORD.
For a transfer with a signal, the write and the subsequent FAA use the same
reliable connection (RC) QP, so successful completion of the FAA implies that
the preceding write has also completed.

The executor matches each successful CQE to its request and marks that request
complete.  Starting at the current CI, it advances past consecutive completed
slots and stops at the first unfinished request.  It writes the updated CI
back to initiator memory (Figure~\ref{fig:roundtrip}).  The initiator need only
observe the CI rather than process individual CQEs.

\paragraph{The engine delivers CQEs directly to the executor.}
For DIC QPs, the engine bypasses the host completion queue and requires no
host polling.  A fixed-depth FIFO absorbs bursts of CQEs and applies upstream
backpressure when nearly full.  Error CQEs do not indicate successful
completion (\S\ref{sec:prototype}).

\paragraph{Compact on-chip completion state.}
CORD rings reside in initiator memory and the host SQ holds backing copies of
generated WQEs.  On chip, the executor maintains ring progress
(Table~\ref{tab:state}) and compact metadata to track in-flight requests
without storing full copies of each request's CORD and WQEs.

\section{Implementation}
\label{sec:implementation}

We implemented DIC on a 400\,Gb/s FPGA RNIC.  The executor adds a pipeline
stage to the existing datapath and reuses the RNIC's RDMA transport and
retransmission mechanisms.

\begin{figure}[t]
  \centering
  \includegraphics[width=\columnwidth]{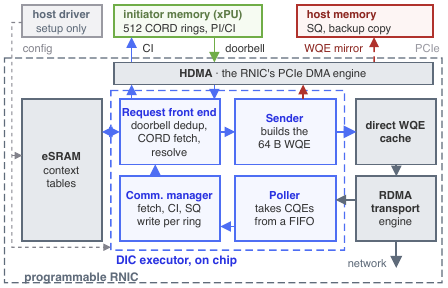}
  \caption{Where the executor's four modules sit in the existing RNIC datapath.
  On-chip memory it reads is on the left, the transmit path it feeds on the right;
  the dashed edge is the host copy kept only for recovery, and the gray lane is
  the driver installing context and per-ring addresses.}
  \label{fig:hardware}
\end{figure}

\begin{table}[t]
\centering
\small
\setlength{\tabcolsep}{2.4pt}
\caption{Main progress and completion state for 512 rings, including the
fixed-depth CQE FIFO.}
\label{tab:state}
\begin{tabular}{@{}p{0.21\columnwidth}p{0.13\columnwidth}p{0.27\columnwidth}p{0.33\columnwidth}@{}}
\toprule
State & Indexed by & Size & Role \\
\midrule
Per-ring progress & ring & $512\times9$\,B $=$ 4.5\,KiB & Fetch position, CI, SQ write position, error code \\
QP$\rightarrow$ring map & QP & $512\times9$\,b $=$ 576\,B & Assigns a CQE to its ring \\
CQE FIFO & --- & $32\times4$\,B $=$ 128\,B & Absorbs completion bursts \\
\bottomrule
\end{tabular}\par
\raggedright\footnotesize
CORD rings reside in initiator memory and WQE backing copies in host memory.
The on-chip FIFO briefly buffers CQEs.\par
\end{table}

\subsection{Executor Datapath}
\label{sec:prototype}

\paragraph{The executor consists of four modules.}
The executor sits behind the RNIC's existing doorbell and queue-context modules
and in front of the host direct-memory-access (DMA) engine
(Figure~\ref{fig:hardware}).  On the forward path, the \emph{front end}
de-duplicates doorbells, fetches CORDs, and resolves the keys, QP, and
send-queue base of the selected ring.  The \emph{sender} takes the resolved
context, builds 64-byte WQEs, and delivers them; the \emph{communication
manager} advances the ring's fetch position and send-queue write position.  On
the return path, the \emph{poller} receives CQEs through a FIFO, the manager
updates the corresponding request's completion status, and the front end
writes the CI back to initiator memory as it advances in order.  Only the
forward path uses the full context resolved for WQE construction.  The
completion path retains compact request metadata.

\paragraph{The executor reuses the existing context storage.}
It reads the QP base and the PI from the existing context RAM by ring number and
shares the CI shadow with existing modules; its own metadata tables live in
on-chip eSRAM.  The tables' address widths set the dimensions fixed at synthesis
time (\S\ref{sec:dimensions}).

\paragraph{The executor reuses the host DMA engine and is not a PCIe master
itself.}
Fetching CORDs, writing back the CI and counters, and writing the host
send-queue copy each use one of three channels of the existing DMA engine.
Generated WQEs enter through the WQE cache's input FIFO and obey its
backpressure.

\begin{table}[t]
\centering
\small
\setlength{\tabcolsep}{4pt}
\caption{Device cost of the executor, from a full-card compile of the
prototype image.}
\label{tab:postfit}
\begin{tabular}{@{}lrrr@{}}
\toprule
Resource & Device & Whole image & DIC executor \\
\midrule
ALMs              & 1{,}356{,}160 & 694{,}904 (51\%) & 20{,}737 (1.5\%) \\
Logic registers   & ---           & 1{,}485{,}868    & 46{,}796 \\
M20K blocks       & 17{,}136      & 8{,}630 (50\%)   & 487 (2.8\%) \\
Block RAM         & 41.8\,MiB     & 14.5\,MiB (35\%) & 878\,KiB (2.0\%) \\
\bottomrule
\end{tabular}
\end{table}

\paragraph{CQEs go straight to the poller.}
The CQs bound to DIC's QPs are configured on the executor side.  The host DMA
engine delivers each CQE for these QPs directly to the poller instead of
writing it to host memory; CQEs of other QPs are written to host completion
queues as usual.  The FIFO in front of the poller back-pressures CQE delivery
when nearly full.  The CQ depth is configured through the GIN context and the
CQ indices are maintained by the NIC; the host creates the CQ object when the
connection is set up and never reads its entries.  DIC reuses the engine's
transport state machine and retransmission logic.

\paragraph{One record holds each ring's three progress pointers.}
The fetch position, the CI, and the send-queue write position are stored in the
same record and updated with one read-modify-write.  The CI reaches initiator
memory with one 32-bit write.

\paragraph{Error completions are counted separately.}
The poller checks each CQE's status and counts error CQEs separately without
forwarding them to the normal completion path.

\subsection{Hardware Dimensions and Cost}
\label{sec:dimensions}

\paragraph{Dimensions are fixed at synthesis time.}
The dimensions fixed at synthesis are 8 address-isolated GIN contexts of 64
ranks each, 512 rings in total; 8 memory handles per ring; and at most 8 CORDs
per fetch.  These values appear in address widths and table depths, and
changing them requires re-synthesis.  The initiator sets the ring depth at
initialization.

Table~\ref{tab:state} lists the sizes of the main progress and completion
structures, and
Table~\ref{tab:postfit} lists the executor's resource use in a full-card
compile of the prototype image.

\paragraph{On-chip storage cost.}
The device has 41.8\,MiB of block RAM, of which the rest of the RNIC image uses
13.6\,MiB.  The DIC executor uses 878\,KiB, about 2.0\% of the total
(Table~\ref{tab:postfit}).

\subsection{NCCL Integration}
\label{sec:driver}

\paragraph{DIC joins NCCL as a GIN backend.}
DIC is implemented as an NCCL GIN backend and reuses NCCL's communicator setup
and plugin lifecycle.  The \texttt{mem-id} returned when symmetric GPU memory is
registered is the opaque memory handle in the CORD; the device handle also
carries the rank's CORD ring base, PI doorbell address, and CI address.  The DIC
backend has no host-side submit, test, or error function, and NCCL's proxy
thread does not poll the CQ.

\paragraph{The adaptation layer installs only the mappings the executor needs.}
The adaptation layer is implemented as device-specific uverbs commands in the
RNIC's existing RDMA driver.  QPs and memory registration remain owned by the
existing subsystem; the adaptation layer only installs memory keys, QP numbers,
send-queue bases, and ring and CI addresses into the executor, so RNIC-private
keys never appear in a CORD.

\section{Evaluation}
\label{sec:evaluation}


The evaluation proceeds from single transfers to the application.
\S\ref{sec:eval-p2p} compares point-to-point latency, bandwidth, and request rate
with direct GPU submission and CPU proxies.  \S\ref{sec:eval-collectives} and
\S\ref{sec:eval-moe} move to all-to-all and to DeepEP's MoE communication, and
\S\ref{sec:eval-ablation} isolates the queue-less delivery of Mechanism \#1
against an executor that only writes the host send queue.
\S\ref{sec:eval-overhead} measures the host CPU each path occupies, and
\S\ref{sec:eval-adaptation} counts the adaptation cost; the NIC-side resource
cost is in \S\ref{sec:dimensions}.

\subsection{Experimental Setup}
\label{sec:eval-setup}
\label{sec:methodology}

\paragraph{Two testbeds.}
We use two testbeds, each with two nodes of eight NVIDIA H20 GPUs and one
400\,Gb/s RNIC per GPU (Table~\ref{tab:testbed}).  The FPGA RNIC testbed runs
DIC, the vendor-provided same-card IBGDA path, the GIN proxy, NVSHMEM's IBRC
proxy, and UCCL-EP. The NVIDIA testbed runs GDAKI and the GIN proxy.

\begin{table}[t]
\centering
\small
\setlength{\tabcolsep}{4pt}
\caption{The two testbeds use GPU driver 535.230.02 and DeepEP PR \#521; the
stock GIN backends use NCCL 2.29.7.}
\label{tab:testbed}
\begin{tabular}{@{}lp{0.30\columnwidth}p{0.30\columnwidth}@{}}
\toprule
           & FPGA RNIC testbed & NVIDIA testbed \\
\midrule
CPU        & Xeon Platinum 8563C & Xeon Platinum 8468V \\
RNIC       & FPGA prototype & ConnectX-7 \\
Switch     & TH5 & DDC \\
\texttt{ib\_write\_lat} & 6.67\,$\mu$s & 4.07\,$\mu$s \\
\texttt{ib\_write\_bw}  & 392\,Gb/s & 392\,Gb/s \\
Paths      & \raggedright DIC, GIN proxy, IBRC, IBGDA, UCCL-EP
           & \raggedright GIN proxy, GDAKI \tabularnewline
\bottomrule
\end{tabular}
\end{table}

\paragraph{Methodology.}
(a) Point-to-point latency uses two GPUs on the same node, each through its
nearest RNIC; latency is the mean \texttt{put+signal} ping-pong round-trip time
(RTT).  Table~\ref{tab:testbed} lists each network's 4-byte
\texttt{ib\_write\_lat} as the base network latency of each testbed.
(b) Point-to-point bandwidth uses two GPUs on the same node, again each through
its own RNIC, and measures each path's concurrency by varying the number of GPU
thread blocks and QPs.
(c) In all-to-all, every path runs the same operation: one 256-thread CTA, one
signal slot per sender, and no barrier between iterations; up to 8 ranks run
within one node and 16 ranks span two nodes. We report the median of three runs.
(d) DeepEP runs with top-$k$ 8, hidden size 7168, 8 experts per rank, FP8
dispatch, BF16 combine, and 8--128 tokens per rank; EP2--EP8 run within one node
and EP16 spans two nodes, with NVLink both disabled and enabled
(Figures~\ref{fig:eval-deepep-off} and~\ref{fig:eval-deepep-on}).
We measure end-to-end latency separately from dispatch and combine.

On the FPGA RNIC, we report mean phase latencies for DIC and IBGDA at EP2--EP8
and medians after rank synchronization at EP16. For the GIN proxy, we take
the median of three run means at EP2 and EP4. At EP8 and EP16, we use eight
communicators with one context each and take the median of the run medians.
On ConnectX-7, we use the benchmark's reported phase times and the median of
three runs for end-to-end latency. UCCL-EP uses CUDA interprocess communication
between local GPUs, so we include it only in the NVLink-enabled phase comparison.
For each UCCL-EP phase, we take the median
of the per-rank medians, then the median across three runs.

\paragraph{Host-resource experiments.}
The host-resource experiments (\S\ref{sec:cpu-proxy}, \S\ref{sec:eval-overhead})
run DeepEP EP16 on the FPGA RNIC testbed.  The CPU-proxy baselines are UEP's
multi-threaded proxy and the GIN proxy backend with 2 and 8 comm groups (2 comms
and 8 comms in Figure~\ref{fig:proxy-cores} and Table~\ref{tab:host}).  We give
each GPU 8, 4, 2, 1, or 0.5 proxy cores and test four host conditions: ideal
pinning, cross-NUMA placement, cores shared with the main thread, and a CPU
quota.  We report end-to-end latency at p50, p99, and p99.9 and measure CPU
use through per-thread CPU sampling.  Host-resource experiments use the best
network configuration for each proxy path and are repeated after warm-up.

For DIC in Table~\ref{tab:host}, we enable NVLink, use eight contexts and
synchronize ranks after each iteration. We report the median of each percentile
across three runs of 19,980 measured iterations per rank. Cross-NUMA placement
moved DIC's helper threads to the remote NUMA node. In the IBGDA measurement,
NVSHMEM's IBRC proxy thread was not moved in the same way; this thread is
outside IBGDA's GPU-direct submission path. The 32-CPU quota per
node caused no additional throttling during the DIC runs.

\subsection{Point-to-Point Performance}
\label{sec:eval-p2p}

\begin{figure*}[t]
  \centering
  \includegraphics[width=\textwidth]{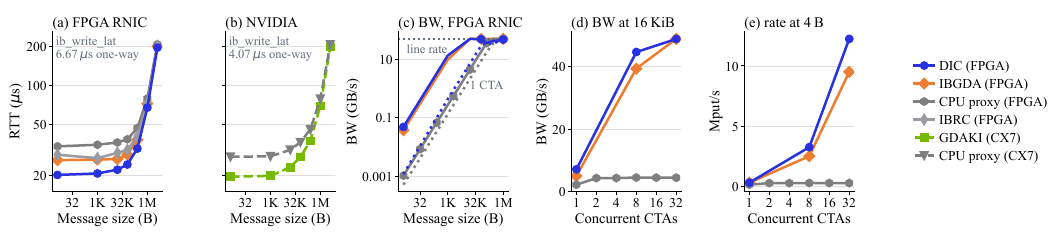}
  \caption{Point-to-point performance. (a,b) path latency on the two testbeds;
  (c,d) bandwidth against message size and initiator parallelism; (e) request
  rate against parallelism.}
  \label{fig:eval-p2p}
\end{figure*}

\begin{figure}[t]
  \centering
  \includegraphics[width=\columnwidth]{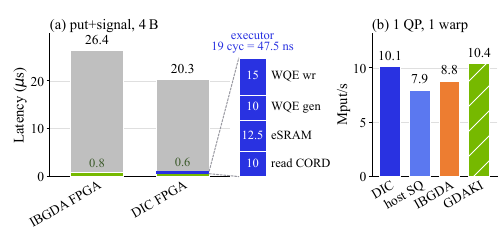}
\caption{DIC micro-characterization. (a) On the FPGA RNIC, GPU-side submission
(green) within the latency of a 4\,B \texttt{put+signal}; (b) request rate for
one QP and one 32-thread warp.}
  \label{fig:latency-breakdown}
\end{figure}

\paragraph{DIC has the lowest latency among FPGA paths at every measured size.}
On the FPGA RNIC testbed (Figure~\ref{fig:eval-p2p}(a)), a 4\,B
\texttt{put+signal} takes 20.3\,$\mu$s with DIC, 26.4\,$\mu$s with same-card
IBGDA, 29.1\,$\mu$s with IBRC, and 33.8\,$\mu$s with the GIN proxy. On the
FPGA RNIC testbed, DIC's latency is below every other measured path at all
tested sizes. Its lead over IBGDA
stays between 4.7 and 6.1\,$\mu$s, so as payload movement dominates, the
relative lead falls from 23\% at 4\,B to 2.6\% at 4\,MiB.  Against the GIN proxy
its latency is 40\% lower at 4\,B and 6\% lower at 4\,MiB.

\paragraph{GPU-side submission cost.}
For a 4\,B \texttt{put+signal}, GPU-side submission takes 595\,ns with DIC
and 799\,ns with same-card IBGDA (Figure~\ref{fig:latency-breakdown}(a)).
The GPU reserves a slot and writes the CORD. The executor handles address
translation and context lookup. Its processing takes 19 cycles (47.5\,ns).

DeepEP writes the payload in GPU memory and fences it before issuing the put.
The entry-fence configuration does not add a system-scope fence before each
put, as in IBGDA; the per-put configuration adds one. In our submission-cost benchmark, moving the system fence from kernel entry to
before each put increases DIC's
GPU-side submission time from 595 to 2{,}481\,ns and its RTT from 20.3 to
22.9\,$\mu$s. We use the entry fence for comparisons with NVSHMEM. This
experiment isolates the effect of fence placement within DIC. The full RTT
also includes processing and transmission outside the GPU submission interval.

\paragraph{Reference on the NVIDIA testbed.}
On the NVIDIA testbed (Figure~\ref{fig:eval-p2p}(b)), GDAKI takes 19.7\,$\mu$s
and the GIN proxy 28.1\,$\mu$s at 4\,B; at 4\,MiB, the GIN proxy takes
4.5\% longer than GDAKI.

\paragraph{Bandwidth grows with initiator parallelism.}
At 16\,KiB (Figure~\ref{fig:eval-p2p}(d)), DIC grows from 7.08\,GB/s with one
cooperative thread array (CTA) to 44.7\,GB/s with 8 CTAs and 48.9\,GB/s with 32,
the network plateau.  Same-card IBGDA grows from 4.95 to 39.4 and 48.9\,GB/s.
Below line rate, DIC reaches up to 1.4 times IBGDA's bandwidth at the same CTA
count. The GIN proxy grows from 2.17\,GB/s with one CTA to about 4.3\,GB/s
with two, with little additional gain from more CTAs. Its concurrency follows
the available proxy threads and host cores, while the GPU side can issue many
concurrent requests.

\paragraph{Small-message request rate.}
Converted to request rate (Figure~\ref{fig:eval-p2p}(e)), the 4\,B bandwidth at
32 CTAs is 12.3\,Mput/s for DIC, 9.4\,Mput/s for IBGDA, and 0.27\,Mput/s for the
GIN proxy.  With one 32-thread warp driving one QP, DIC sustains
10.1\,Mput/s and IBGDA 8.8\,Mput/s (Figure~\ref{fig:latency-breakdown}(b)).
\subsection{Collective Performance}
\label{sec:eval-collectives}

\begin{figure}[t]
  \centering
  \includegraphics[width=\columnwidth]{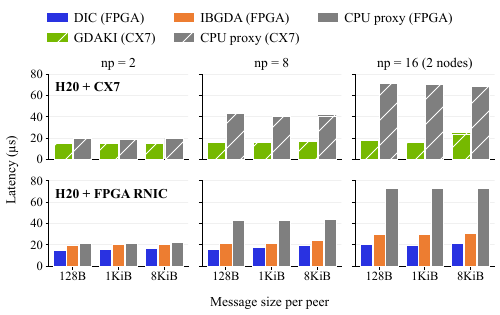}
  \caption{Small-message all-to-all latency on the two H20 testbeds.}
  \label{fig:eval-alltoall}
\end{figure}

\paragraph{Small-message latency as the rank count grows.}
Figure~\ref{fig:eval-alltoall} shows small-message latency on both testbeds.
On the FPGA RNIC, DIC takes 14.9--21.6\,$\mu$s for up to 8\,KiB per peer,
17--35\% less than same-card IBGDA. At 128\,B per peer, increasing the rank
count from 2 to 16 raises latency from 14.93 to 20.16\,$\mu$s for DIC and
from 21.73 to 72.67\,$\mu$s for the GIN proxy. The per-put fence mode
adds 1.1--2.9\,$\mu$s to DIC's small-message latency. In separate large-message
tests, at 4\,MiB per peer, DIC is 0.1--4.8\% faster than IBGDA across the
tested rank counts, and at 16 ranks it moves 47.8\,GB/s through each RNIC,
98\% of the \texttt{ib\_write\_bw} peak.

\paragraph{Reference on the NVIDIA testbed.}
On the NVIDIA testbed, messages up to 1\,KiB take 14.6--17.5\,$\mu$s with GDAKI
and 19.0--71.5\,$\mu$s with the GIN proxy. At 16 ranks, proxy latency is
4.1 times GDAKI's at 128\,B and 4.3 times GDAKI's at 1\,KiB.
\subsection{DeepEP MoE Communication}
\label{sec:eval-moe}

\begin{figure*}[t]
  \centering
  \includegraphics[width=\textwidth]{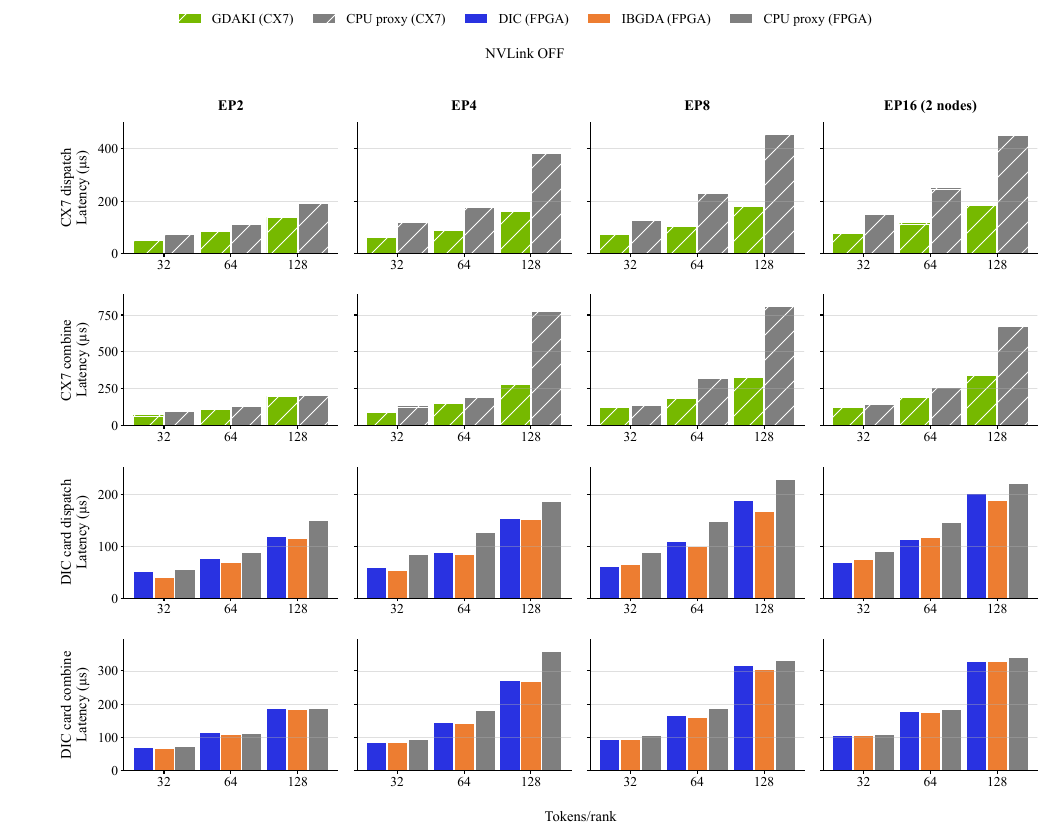}
  \caption{DeepEP phase latencies with NVLink disabled on the ConnectX-7 and FPGA RNIC testbeds.}
  \label{fig:eval-deepep-off}
\end{figure*}

\begin{figure}[t]
  \centering
  \includegraphics[width=\columnwidth]{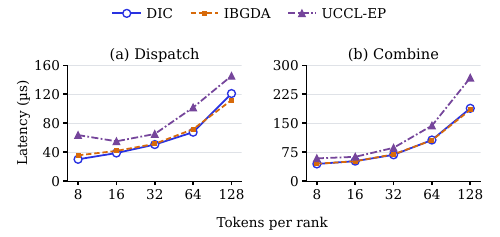}
  \caption{DeepEP phase latencies at EP16 with NVLink enabled on the FPGA RNIC testbed.}
  \label{fig:eval-deepep-on}
\end{figure}

\paragraph{Dispatch latency depends on batch size.}
Figure~\ref{fig:eval-deepep-off} shows 32--128 tokens per rank with NVLink
disabled. Including the smaller batches of 8 and 16 tokens, DIC's dispatch
latency at 8--32 tokens is 4.6--9.9\% lower than same-card IBGDA's at EP8 and
EP16. At 64 tokens, it is 9.7\% higher at EP8 but 4.5\% lower at EP16.
At 128 tokens, it is 12.7\% and 6.7\% higher, respectively. Combine latency
stays within 3.4\% of IBGDA's at EP8 and within 4.6\,$\mu$s at EP16.

\paragraph{The GIN proxy has similar phase latencies at EP8 and EP16.}
On the FPGA RNIC at 128 tokens per rank, median dispatch and combine take
228.5 and 330.5\,$\mu$s at EP8 and 220.0 and 341.4\,$\mu$s at EP16.
At EP16, the corresponding times are 200.5 and 327.4\,$\mu$s for DIC and
187.9 and 328.2\,$\mu$s for IBGDA.

\paragraph{ConnectX-7 with NVLink disabled.}
At EP16 and 128 tokens per rank, GDAKI takes 182.3\,$\mu$s for dispatch and
338.0\,$\mu$s for combine, versus 452.9 and 673.8\,$\mu$s for the GIN proxy.
In separate end-to-end measurements at this batch size, the proxy takes
2.5--4.7 times as long as GDAKI across EP2--EP16.

\paragraph{NVLink-enabled communication.}
At EP16, local peers use NVLink while remote peers still use the FPGA RNIC
(Figure~\ref{fig:eval-deepep-on}). At 128 tokens per rank, dispatch and
combine take 121.1 and 188.7\,$\mu$s for DIC, 112.0 and 184.8\,$\mu$s for
IBGDA, and 145.5 and 267.9\,$\mu$s for UCCL-EP.

\subsection{Queue-less Delivery against Host-SQ-Only Submission}
\label{sec:eval-ablation}

\paragraph{What the comparison isolates.}
Mechanism \#1 writes each WQE to the host send queue and also delivers it
directly into the engine's WQE cache (\S\ref{sec:wqe-custody}).  We compare it
with a variant of the same executor that writes WQEs only to the host send queue
and rings the engine, which then fetches every WQE from host memory as it does
for host submission.  This paired comparison uses a different DIC build from
the main experiments, with one QP and one 32-thread warp for both configurations.

\paragraph{Direct delivery removes 2.7\,$\mu$s from a small-message RTT.}
The RTT of a 4\,B \texttt{put+signal} is 24.4\,$\mu$s with direct delivery and
27.1\,$\mu$s with host-SQ-only submission.  The gap stays at
2.1--2.7\,$\mu$s up to 256\,KiB and disappears at 512\,KiB and above.  In the
same configuration, the bare-put rate is 10.1\,Mput/s with direct delivery and
7.94\,Mput/s without it, 27\% higher (Figure~\ref{fig:latency-breakdown}(b)).

\paragraph{The saved fetch matters most for small messages.}
Direct delivery avoids fetching a WQE from host memory on a cache hit. The
2.7\,$\mu$s difference measures the end-to-end effect of changing the delivery
path in this configuration. For larger messages, the fetch can overlap data
transfer, narrowing the latency gap.

\subsection{Host CPU Use}
\label{sec:eval-overhead}

\S\ref{sec:cpu-proxy} showed how many cores a CPU proxy needs and how host
conditions affect it (Figure~\ref{fig:proxy-cores}, Table~\ref{tab:host}).  This
section distinguishes idle CPU use from busy threads during communication.

\paragraph{Idle CPU use.}
With DIC, one NCCL RMA progress thread per rank accounts for nearly all
8.0 logical CPUs used per eight-GPU node at idle. The NIC executor handles
individual requests. Across the four host conditions in Table~\ref{tab:host},
DIC's end-to-end p50 ranges from 129 to 130\,$\mu$s and its p99.9 from
156 to 157\,$\mu$s.

\paragraph{Busy threads include application threads.}
Host CPU use differs across paths.  We sample every thread for 15\,s while DeepEP runs.  At EP8, a DIC rank uses one
thread above 50\% CPU, the benchmark's main thread waiting for GPU completion;
an IBGDA rank uses one to three, and a GIN
proxy rank uses 16 to 17.  At EP16 across two nodes, a DIC rank uses two and a
GIN proxy rank 17. These counts include the main thread when it exceeds
the threshold. With eight communicators the GIN proxy runs eight progress
threads and eight RMA proxy threads per rank. UCCL-EP uses four polling
threads per GPU.

\paragraph{Proxy parallelism and tail latency.}
At EP8 with NVLink disabled and 128 tokens per rank, increasing the number of
GIN communicators from two to eight at a fixed total of eight contexts lowers
median dispatch latency by 20.1\%. Yet the fraction of per-rank end-to-end
samples above 1\,ms rises from 6.80\% to 19.64\%, and the fraction above
5\,ms rises from zero to 5.51\%. The median of the run means rises from
789.7 to 1,159.2\,$\mu$s. With eight communicators it is 826.5\,$\mu$s at EP16.

\subsection{Adaptation Cost}
\label{sec:eval-adaptation}

\paragraph{DIC's device-side code does not depend on the NIC.}
DIC's device-side code shares one set of headers with NCCL's GIN proxy backend,
414 lines in total, and contains no WQE, doorbell, or CQE format.
The implementations in Table~\ref{tab:loc} contain 557--3{,}999 lines of
NIC-specific device code per backend.
NCCL's GPI backend also only publishes descriptors, with about 900 device-side
lines, but it requires a Spectrum-X NIC~\cite{nccl-gpi-docs}
(\S\ref{sec:related-work}).
Supporting another RNIC requires an executor and driver integration for that
NIC. We evaluate one such implementation on the FPGA RNIC.

\section{Related Work}
\label{sec:related-work}

\paragraph{Work on WQE construction.}
Unat et al.~\cite{unat2026landscape} distinguish the initiator, which decides
what to communicate, from the submitter, which hands work to the network;
Baydamirli et al.~\cite{baydamirli2026dissecting} further point out that either
the CPU or the GPU can build the WQE, independently of who submits it.  Two
common software paths use host proxy threads or GPU threads to build WQEs.
DIC places both
construction and submission on the NIC, and the initiator publishes only its
communication intent.

\paragraph{The host builds the WQE.}
NVSHMEM IBRC, the proxy backend of NCCL GIN~\cite{hamidouche2026gin},
UEP~\cite{mao2026ucclep}, and MSCCL++'s PortChannel~\cite{hwang2026mscclpp}
build and submit WQEs on host threads to stay portable across GPUs and NICs.
Perseus~\cite{oh2026perseus} and Baydamirli et
al.~\cite{baydamirli2026dissecting} report that a tuned proxy approaches or
matches direct GPU submission in their tests, and KIWI~\cite{yan2026kiwi}
reports lower latency and higher bandwidth than GDA for its proxy path, while
dedicating host cores to the proxy~\cite{chung2026cpuslowdown}.  DIC
uses no host proxy thread to process each request on the normal path.

\paragraph{The GPU builds the WQE.}
GPUrdma~\cite{daoud2016gpurdma} and GPU-initiated
OpenSHMEM~\cite{hamidouche2020gio} first let GPU kernels build NIC commands
directly; IBGDA, GDAKI~\cite{hamidouche2026gin}, rocSHMEM
GDA~\cite{rocshmem-docs}, ROCm XIO~\cite{rocm-xio}, and
EFA-GDA~\cite{aws-gin,nccl-2312-notes} follow this approach, with one
device-side implementation per NIC.  FlexDriver~\cite{eran2022flexdriver} builds
the NIC driver into accelerator hardware, in the same direction.  Concurrent
work, Obaleth~\cite{baydamirli2026compiling}, is a compiler that lowers
communication to backends such as mlx5 and EFA; the descriptor format is fixed
into GPU code at compile time, with one backend per NIC.  CORD could serve as one
more backend for such a compiler, and the two are complementary.

\paragraph{NIC-side proxies and programmable NICs.}
Lynx~\cite{tork2020lynx} lets a SmartNIC run the data and control planes of
network services for accelerators in place of the CPU, targeting
receive-driven server workloads.  Blink~\cite{siavashi2026blink} hands LLM
serving's request handling to a SmartNIC and scheduling to a persistent GPU
kernel, taking the host CPU out of the steady-state inference path.
BluesMPI~\cite{bayatpour2021bluesmpi} and Khalilov et
al.~\cite{khalilov2024offload} offload the progress engine of MPI collectives to
BlueField's Arm cores and DPA, respectively; what they offload are
host-initiated collectives.  FpgaNIC~\cite{wang2022fpganic} implements reliable
transport in an FPGA and allows GPUs to initiate directly, but the GPU still
operates the NIC's doorbell and status registers.  ACCL+~\cite{he2024acclplus}
offloads entire collectives, sPIN~\cite{hoefler2017spin} runs handlers on the
receive path, RingLeader~\cite{lin2023ringleader} offloads intra-server
orchestration, and Tiara~\cite{li2026tiara} runs pre-registered programs on a
memory-side NIC.  DIC defines its interface at the granularity of a single
one-sided operation on the send path.  It reuses the existing RDMA
engine and transport and leaves topology, scheduling, and decomposition to the
communication library.

\paragraph{Redesigning the RDMA interface.}
PRISM~\cite{burke2021prism} adds primitives for distributed systems,
1RMA~\cite{singhvi2020onerma} removes connections and leaves ordering and retry
to software, LITE~\cite{tsai2017lite} refers to keys indirectly through handles,
and Ens\=o~\cite{sadok2023enso} replaces descriptor rings with a streaming
interface.  These works redraw the host--NIC interface, and their initiator is a
CPU that can hold arbitrary per-connection state.  DIC redraws the xPU--NIC
interface, and its initiator holds only opaque memory handles.  UCX, MPI-3 RMA,
OpenSHMEM, and
MSCCLang~\cite{shamis2015ucx,gerstenberger2013mpi3,chapman2010openshmem,cowan2023mscclang}
unify semantics in software, and MPI-xCCL~\cite{chen2023mpixccl} and
HetCCL~\cite{kim2026hetccl} add another unifying layer above the vendors'
collective libraries, but all still dispatch to hardware-specific code;
Falcon~\cite{singhvi2025falcon} replaces the transport protocol below the
submission interface.

\paragraph{NIC-side request construction.}
OpenRDMA~\cite{ji2026openrdma} uses an 8-byte doorbell token submitted by the
GPU to reconstruct a WQE from preconfigured context.  It also provides reliable
multipath transport.  NCCL's GPU-Push Interface (GPI) delegates communication
control to a NIC engine~\cite{nccl-gpi-docs,nccl-issue-2226}.  On Spectrum-X
platforms that support GPI~\cite{hpcx-spcx}, the GPU writes 64-byte descriptors~\cite{nccl-gpi-source} directly into a ring in NIC memory.

DIC places the request ring in initiator memory.  The NIC-local executor
fetches each CORD and builds WQEs using preconfigured context and the source
and destination offsets in the request.  To reuse the existing RDMA engine,
the executor uses the host send queue as backing storage for the WQE cache
and reports completion progress to the initiator through a per-ring consumer
index (CI) (\S\ref{sec:executor}).

\section{Conclusion}
\label{sec:conclusion}

\paragraph{DIC lets the NIC build the WQE.}
In MoE, an xPU kernel decides the peer, offset, and length of every fine-grained
communication request at run time.  In the two common software paths, a CPU
proxy builds the WQE on host threads, and direct GPU submission builds it on
GPU threads, which requires device code
to understand the RNIC's private formats.  DIC lets the initiator publish CORDs
and has a NIC-local executor fill in the NIC-side context, build WQEs, and submit
them to the existing RDMA engine.

\paragraph{DIC achieves latency comparable to direct GPU submission without
per-request host involvement.}
With two GPUs on the same node, each using its own RNIC, a 4-byte
\texttt{put+signal} round trip takes 20.3\,$\mu$s with DIC versus 26.4\,$\mu$s
with the RNIC vendor's IBGDA port.  With NVLink disabled, DeepEP dispatch at EP8 and EP16 is 5--10\%
faster with DIC than with IBGDA at up to 32 tokens per rank and 7--13\% slower
at 128 tokens per rank.  The difference in combine latency is at most 3.4\%
at EP8 and 4.6\,$\mu$s at EP16.  The executor reuses the existing RDMA engine
and tracks request completion with compact metadata.  No host proxy thread
needs to process individual requests on the normal path.

\bibliographystyle{unsrt}
\bibliography{references}

\end{document}